\documentclass[11pt,a4paper]{article}
\usepackage[margin=2.25cm]{geometry}
\usepackage[T1]{fontenc}
\usepackage[utf8]{inputenc}
\usepackage{mathptmx}
\usepackage{microtype,amsmath,amssymb,graphicx,booktabs,tabularx,array,xcolor,tikz,pgfplots,caption,titlesec,xspace,hyperref}
\usetikzlibrary{arrows.meta,positioning,calc,fit,backgrounds}
\pgfplotsset{compat=1.18}
\definecolor{navy}{HTML}{183A54}\definecolor{teal}{HTML}{147D78}\definecolor{blue}{HTML}{326CA6}\definecolor{orange}{HTML}{B96624}\definecolor{muted}{HTML}{526477}\definecolor{pale}{HTML}{E9F2F7}\definecolor{mint}{HTML}{E6F4EF}\definecolor{warm}{HTML}{FFF0E2}
\definecolor{originalLinkBlue}{rgb}{0,0,1}
\hypersetup{colorlinks=true,linkcolor=originalLinkBlue,citecolor=originalLinkBlue,urlcolor=originalLinkBlue,pdftitle={Topology-Aware Ensemble Learning with Native-Resolution Refinement for UAV Pavement Crack Segmentation},pdfauthor={Dejene Mengistu Sime}}
\titlespacing*{\section}{0pt}{8pt plus 2pt}{3pt}
\titlespacing*{\subsection}{0pt}{6pt plus 2pt}{2pt}

\tikzset{box/.style={rounded corners=3pt,draw=navy!65,fill=pale,align=center,inner sep=5pt,font=\small},conv/.style={box,fill=mint,draw=teal},ref/.style={box,fill=warm,draw=orange},arr/.style={-{Latex[length=2.2mm]},semithick,draw=navy!80},dasharr/.style={arr,dashed,draw=orange},smalllabel/.style={font=\scriptsize,text=muted,align=center},group/.style={rounded corners=5pt,draw=navy!25,fill=navy!3,inner sep=7pt}}
\newcommand{\method}{\textsc{NEST-Crack}\xspace}
\newcommand{\BCE}{\mathcal L_{\mathrm{BCE}}}\newcommand{\Dice}{\mathcal L_{\mathrm{Dice}}}\newcommand{\CL}{\mathcal L_{\mathrm{cl}}}
\begin{document}
\begingroup
\renewcommand{\thefootnote}{\fnsymbol{footnote}}
\begin{center}
{\Large\bfseries Topology-Aware Ensemble Learning with Native-Resolution Refinement for UAV Pavement Crack Segmentation\par}
\vspace{9pt}{\large Dejene Mengistu Sime$^{1,2}$\footnotemark}\\[3pt]
{\small $^1$Faculty of Infor-X, Xidian University, Xi'an, China\\$^2$Guangzhou Institute of Technology, Xidian University, Guangzhou, China}
\end{center}
\footnotetext{\textit{Technical preprint, December 2026.} Dejene Mengistu Sime is the corresponding author. Code and pretrained checkpoints: \url{https://github.com/djene-mengistu/UAV-Crack-Segmentation}. Benchmark entry (djene-XDU): \url{http://vlp.chd.edu.cn/tasks/method/327}.}
\endgroup
\setcounter{footnote}{0}
\vspace{3pt}
\begin{abstract}
Accurate segmentation of pavement cracks in unmanned aerial vehicle (UAV) imagery is difficult because cracks are thin, fragmented and visually similar to background textures. This report presents \method, a benchmark-oriented framework combining heterogeneous segmentation models, native-resolution residual refinement and topology-aware supervision. The released model uses a MiT-B0 encoder with stride-2 initial embedding, a UPer decoder and an optional residual head that jointly processes RGB information and segmentation logits. Training combines binary cross-entropy, Dice and a centreline loss. An ensemble-aware objective additionally optimizes one member against ground-truth masks through a fixed probability mixture of the other models. The complete seven-member system uses weighted probability fusion and four-view flip augmentation. On the hidden 300-image UAV-CrackX test set, the system achieved 82.83\% mean intersection over union (mIoU), 68.00\% crack IoU and 80.96\% crack F1, recording the highest displayed mIoU on 11 November 2026. The released standalone model achieved 81.73\% mIoU. Earlier ensemble members used unlabelled submission images, making the full system transductive. The public release includes two checkpoints and a supervised reference implementation, but not the complete historical ensemble pipeline.

\end{abstract}
\section{Introduction}
UAV-based pavement inspection enables road-surface imaging without placing surveyors directly in traffic. However, aerial images differ from ground-level imagery in viewing geometry, apparent crack width, motion blur and background texture \cite{shan2024,shan2025}. Thin cracks are particularly vulnerable to information loss during spatial downsampling. Furthermore, high pixel accuracy can hide poor foreground segmentation: the reported ensemble accuracy is 97.76\%, while crack IoU is 68.00\%. Prior studies on industrial defect segmentation have addressed sparse annotations and weak defect responses using saliency-guided transformer attention and pixel-level contrastive learning \cite{stac}, as well as cross-sample prototype matching and multiscale spatial consistency \cite{promsc}. These challenges are also relevant to UAV crack segmentation, where fine foreground structures must be distinguished from complex backgrounds.

\method addresses these challenges through three complementary mechanisms: (1) a heterogeneous mixture of transformer and convolutional predictors; (2) a native-resolution RGB/logit residual head that preserves access to fine image detail; and (3) topology-aware and ensemble-aware training objectives. The principal methodological distinction is the ground-truth-supervised refinement of a trainable member within a fixed heterogeneous mixture. This technical report documents the benchmark system and the released models; the individual effects of the components are not established by controlled ablations.
\section{Related work}
DeepCrack \cite{deepcrack} and CrackFormer \cite{crackformer} learn hierarchical crack representations. General segmentation architectures such as U-Net, DeepLabv3+ and SegFormer \cite{unet,deeplab,segformer} provide alternative local and global feature representations. UPerNet \cite{uper} aggregates multi-scale features, while clDice \cite{cldice} and skeleton recall \cite{skeleton} encourage thin-structure connectivity. Deep ensembles \cite{ensemble} and test-time augmentation \cite{tta} combine multiple predictions; consistency learning and cross-pseudo supervision \cite{mean,cps,fixmatch} can exploit unlabelled images. In industrial defect segmentation, simEps \cite{simeps} combines pairwise similarity-map consistency with ensemble-generated cross-pseudo labels, while UAPS \cite{uaps} uses uncertainty estimates and dynamically mixed decoder predictions to improve pseudo-label reliability. STAC \cite{stac} targets weakly supervised defect localization through saliency-guided attention and pixel-level contrastive learning, whereas ProMSC \cite{promsc} aligns labelled and unlabelled representations through prototype matching and multiscale spatial correlation. These methods motivate the use of complementary predictions and spatially coherent supervision. Unlike pseudo-label-based training, the mixture-aware refinement in \method\ uses ground-truth masks to optimize one member within a fixed probability mixture. The native-resolution residual head and centreline loss additionally target fine crack geometry.
\section{Dataset and evaluation protocol}
UAV-CrackX \cite{shan2025} comprises 1,500 images at 4$\times$, 8$\times$ and 16$\times$ magnification (500 per subset), acquired at a reported 50 m altitude. The benchmark uses $672\times378$-pixel patches (width $\times$ height), obtained from source frames of $2688\times1512$ pixels. The benchmark provides 1,200 labelled images and 300 unlabelled test images for online evaluation \cite{benchmark}.

\begin{table}[h]\centering\caption{Data partitions and checkpoint provenance. The two development splits are distinct.}\label{tab:data}
\small\begin{tabularx}{\linewidth}{@{}lrrX@{}}\toprule
Stage & Train & Validation & Purpose \\ \midrule
Original standalone & 934 & 266 & Selected EMA checkpoint at epoch 52 \\
Refinement & 1,000 & 200 & Capture-group-disjoint development split \\
Final refit & 1,200 & -- & Two epochs using all public labels \\
Hidden test & -- & -- & 300 images; platform evaluation \\
\bottomrule\end{tabularx}\end{table}
The original standalone and refined checkpoints have different training histories \cite{repo}. The 200-image development split was repeatedly used for refinement and threshold selection. After refitting on all 1,200 labels, the refined checkpoint cannot be evaluated independently on those labels. Earlier MiT and ConvNeXt ensemble members also used unlabelled submission imagery during cross-supervision and consistency training. No hidden test labels were accessed, but the reported full system is transductive.
\section{Method}
\subsection{Overall framework}
\begin{figure}[h]\centering
\begin{tikzpicture}[x=1cm,y=1cm]
\node[box,text width=2.1cm,minimum height=1.05cm] (input) at (0,0) {UAV RGB\\$672\times378$};
\node[smalllabel] at (0,-.85) {Four flip views};
\node[box,text width=3.4cm] (mit) at (4,1.85) {\textbf{MiT-B0 / UPer}\\Earlier (0.14)\\Refined (0.14)};
\node[conv,text width=3.4cm] (cn) at (4,0) {\textbf{ConvNeXt}\\Earlier, recent (0.14 each)\\DINOv3-S (0.24)};
\node[box,text width=3.4cm,fill=blue!8] (unet) at (4,-1.85) {\textbf{ResNet34 U-Net}\\Refit (0.15)\\Crop-trained (0.05)};
\begin{scope}[on background layer]\node[group,fit=(mit)(cn)(unet)] {};\end{scope}
\node[box,text width=2.25cm,minimum height=1.4cm] (fusion) at (8.05,0) {\textbf{Probability fusion}\\$\sum_i w_i p_i$\\inverse flip + mean};
\node[ref,text width=2.1cm,minimum height=1.4cm] (output) at (11.55,0) {\textbf{Crack mask}\\$\bar p\geq0.44$\\$672\times378$};
\draw[arr] (input.east)--++(.35,0) |- (mit.west);\draw[arr] (input)--(cn);\draw[arr] (input.east)--++(.35,0) |- (unet.west);
\draw[arr] (mit.east)--++(.45,0) |- (fusion.west);\draw[arr] (cn)--(fusion);\draw[arr] (unet.east)--++(.45,0) |- (fusion.west);\draw[arr] (fusion)--(output);
\end{tikzpicture}
\caption{Inference overview of \method. The seven members are grouped by backbone family; weights refer to individual probability maps. The refined MiT member is detailed in Fig.~\ref{fig:architecture}.}\label{fig:overall}
\end{figure}
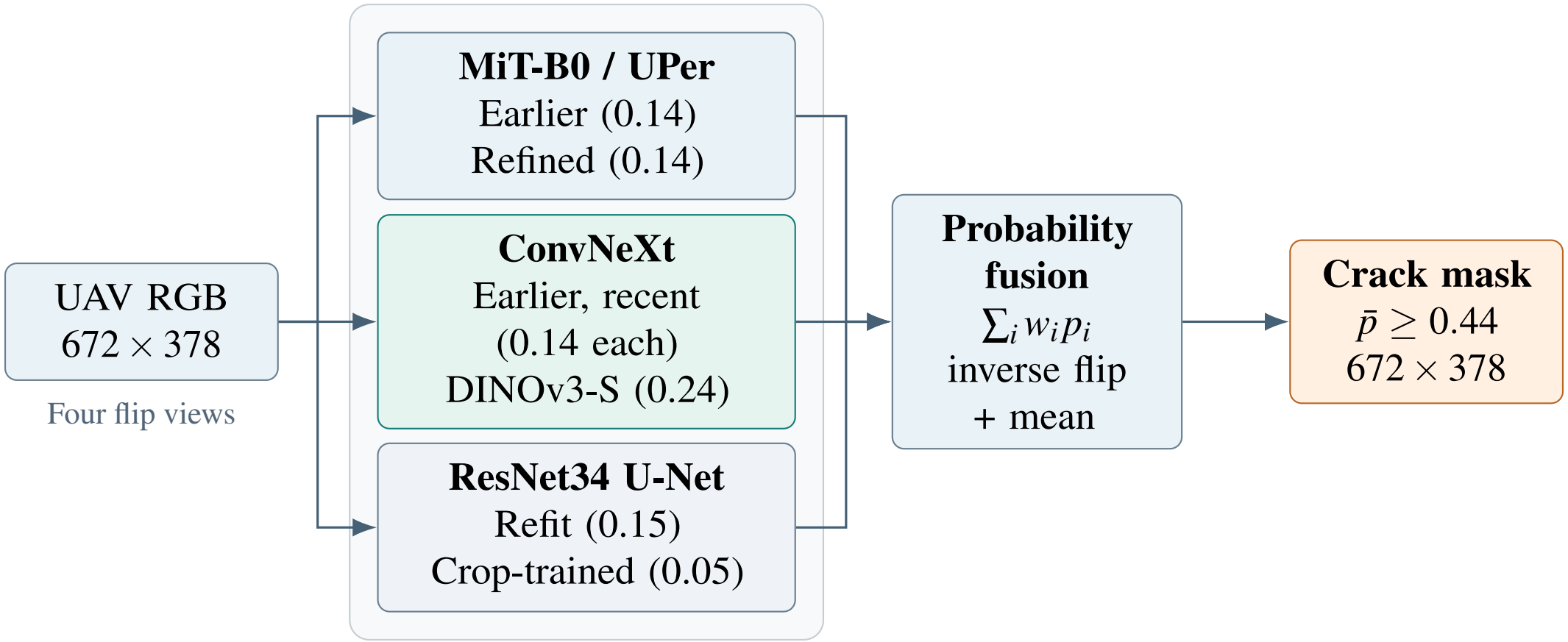

Figure~\ref{fig:overall} summarizes the seven-member submission. Each member predicts a crack probability map. The model families are intended to provide complementary representations of global context, pavement texture and local crack detail. Their probabilities are combined using fixed weights rather than a learned fusion network.
\subsection{Heterogeneous model mixture}
Table~\ref{tab:members} specifies the submitted mixture. The ConvNeXt models \cite{convnext} include a DINOv3-pretrained ConvNeXt-S \cite{dino}; the ResNet34 \cite{resnet} models use U-Net decoders and different training histories. The seven weights sum to one. The public release contains the standalone MiT and the refined MiT checkpoints; the other historical ensemble checkpoints are not released.
\begin{table}[h]\centering\small\caption{Fixed ensemble composition and release scope.}\label{tab:members}
\begin{tabularx}{\linewidth}{@{}Xlr@{}}\toprule Member & Role & Weight \\ \midrule
MiT-B0 / UPer-128 (earlier) & Transformer context & 0.14 \\
MiT-B0 / UPer-128 + residual head & Refined transformer & 0.14 \\
ConvNeXt (earlier) & Convolutional features & 0.14 \\
ConvNeXt (recent) & Alternative training regime & 0.14 \\
ConvNeXt-S (DINOv3) & Self-supervised initialization & 0.24 \\
ResNet34 U-Net (refit) & Local features & 0.15 \\
ResNet34 U-Net (crop-trained, refit) & Alternative crop regime & 0.05 \\
\midrule Total && 1.00 \\ \bottomrule\end{tabularx}\end{table}
\subsection{MiT-B0 with native-resolution residual refinement}
The released MiT-B0 encoder \cite{repo} uses a stride of two in its first patch embedding instead of the conventional stride of four \cite{segformer}. Four encoder stages produce 32, 64, 160 and 256 channels, with relative spatial strides 2, 4, 8 and 16. Each stage contains two spatial-reduction attention blocks with head counts $(1,2,5,8)$, reduction ratios $(8,4,2,1)$ and a fourfold MLP expansion. The overlapping patch embeddings use kernels $(7,3,3,3)$ and stride 2 in every stage. For a padded $384\times672$ input (height $\times$ width), the four feature grids are $192\times336$, $96\times168$, $48\times84$ and $24\times42$. The UPer decoder uses adaptive average pyramid pooling at scales $\{1,2,3,6\}$, 128-channel top-down feature fusion and a $1\times1$ segmentation classifier. Unlike the deepest encoder feature, the fused decoder prediction is produced on the stride-2 grid before bilinear upsampling to input size.
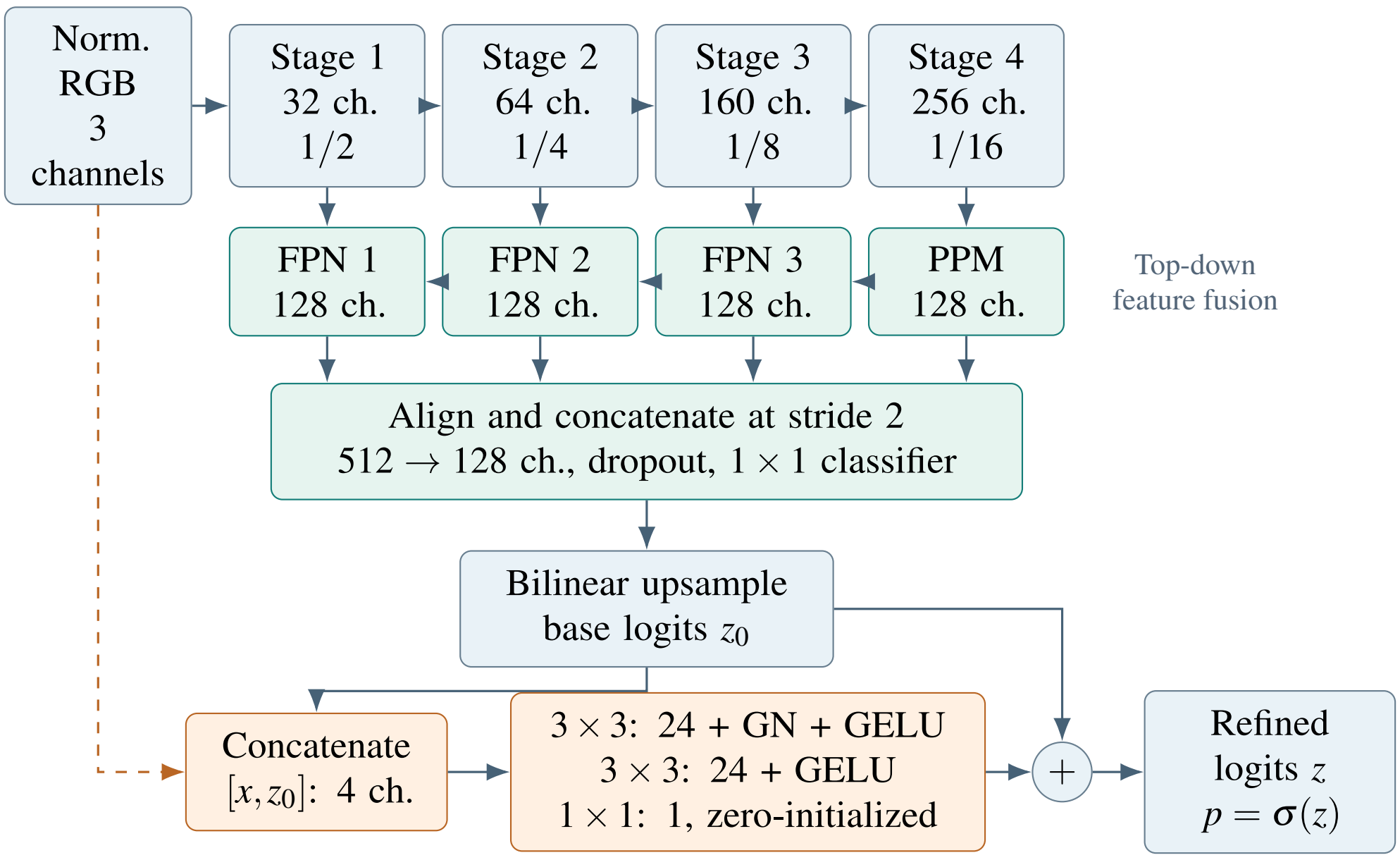
\begin{figure}[h]\centering
\begin{tikzpicture}[x=1cm,y=1cm]
\node[box,text width=1.4cm] (rgb) at (0,0) {Norm. RGB\\3 channels};
\foreach \i/\xx/\cc/\ss in {1/2.15/32/2,2/4.15/64/4,3/6.15/160/8,4/8.15/256/16}{
\node[box,text width=1.48cm,minimum height=1.05cm] (s\i) at (\xx,0) {Stage \i\\\cc\ ch.\\$1/\ss$};}
\draw[arr] (rgb)--(s1);\draw[arr] (s1)--(s2);\draw[arr] (s2)--(s3);\draw[arr] (s3)--(s4);
\node[conv,text width=1.48cm] (ppm) at (8.15,-1.65) {PPM\\128 ch.};
\foreach \i/\xx in {1/2.15,2/4.15,3/6.15}{\node[conv,text width=1.48cm] (f\i) at (\xx,-1.65) {FPN \i\\128 ch.};\draw[arr] (s\i)--(f\i);}
\draw[arr] (s4)--(ppm);\draw[arr] (ppm)--(f3);\draw[arr] (f3)--(f2);\draw[arr] (f2)--(f1);
\node[conv,text width=6.7cm] (fuse) at (5.15,-3.15) {Align and concatenate at stride 2\\$512\rightarrow128$ ch., dropout, $1\times1$ classifier};
\foreach \n in {f1,f2,f3,ppm}{\draw[arr] (\n.south)--(\n.south |- fuse.north);}
\node[box,text width=3.15cm] (base) at (5.15,-4.72) {Bilinear upsample\\base logits $z_0$};\draw[arr] (fuse)--(base);
\node[ref,text width=2.1cm] (cat) at (2.05,-6.25) {Concatenate\\$[x,z_0]$: 4 ch.};
\node[ref,text width=4.1cm] (head) at (6.1,-6.25) {$3\times3$: 24 + GN + GELU\\$3\times3$: 24 + GELU\\$1\times1$: 1, zero-initialized};
\node[box,circle,inner sep=2pt] (plus) at (9.05,-6.25) {$+$};
\node[box,text width=2cm] (out) at (11,-6.25) {Refined logits $z$\\$p=\sigma(z)$};
\draw[dasharr] (rgb.south)--++(0,-5.0) |- (cat.west);\draw[arr] (base.south)--++(0,-.22)-|(cat.north);\draw[arr] (cat)--(head);\draw[arr] (head)--(plus);\draw[arr] (base.east)-|(plus.north);\draw[arr] (plus)--(out);
\node[smalllabel] at (10.3,-1.65) {Top-down\\feature fusion};
\end{tikzpicture}
\caption{Architecture of the refined MiT-B0 member. The top-down UPer feature pyramid merges all four encoder stages at stride 2. The residual head receives the normalized RGB tensor and upsampled logits and adds a one-channel correction. Spatial ratios refer to the padded network input; padding is removed before producing the final mask. GN denotes GroupNorm.}\label{fig:architecture}
\end{figure}
Let $x\in\mathbb R^{3\times H_p\times W_p}$ denote the normalized, padded RGB tensor, and let $E$ and $D$ denote the MiT encoder and UPer decoder. The base logit map is upsampled to the input grid, then corrected by a residual detail head $h_\theta$:
\begin{align}
z_0 &= \operatorname{Up}_{H_p,W_p}\!\left(D(E(x))\right), \label{eq:base}\\
\Delta z &= h_\theta\!\left([x,z_0]\right), \label{eq:delta}\\
z &= z_0+\Delta z, \qquad p=\sigma(z). \label{eq:refine}
\end{align}
Here $[\cdot,\cdot]$ denotes channel concatenation, $\operatorname{Up}$ is bilinear upsampling, and $\sigma$ is the sigmoid. The logits and residual each have one channel. For the benchmark patches, $(H_p,W_p)=(384,672)$; the final prediction is cropped to $(378,672)$. The head has three convolutions (4$\rightarrow$24$\rightarrow$24$\rightarrow$1 channels; kernels $3\times3$, $3\times3$, $1\times1$), with GroupNorm (four groups) after the first convolution and GELU after the first two. The final convolution starts with zero weights and bias, so the initial refined prediction equals the base prediction. This does not guarantee improvement; it provides a stable starting point for learning corrections.
\subsection{Topology-aware segmentation objective}
Let $y_u\in\{0,1\}$ denote the reference label at pixel $u$, $p_u=\sigma(z_u)$ its predicted crack probability, and $\Omega$ the valid (unpadded) pixel domain. We first define the losses for one image; the implementation averages them over the batch. The binary cross-entropy (BCE) and soft Dice losses are
\begin{align}
\BCE(p,y) &= -\frac{1}{|\Omega|}\sum_{u\in\Omega}
\big[y_u\log p_u+(1-y_u)\log(1-p_u)\big], \label{eq:bce}\\
\Dice(p,y) &= 1-\frac{2\sum_{u\in\Omega}p_u y_u+1}
{\sum_{u\in\Omega}p_u+\sum_{u\in\Omega}y_u+1}. \label{eq:dice}
\end{align}
For individual-model supervision, BCE is evaluated directly from logits using the numerically stable BCE-with-logits implementation. The Dice smoothing constant is one.

To encourage crack continuity, we use a clDice-inspired centreline term \cite{cldice}. Let $s_p=\mathcal S_5(p)$ be the soft predicted skeleton, computed by differentiable morphological operations with five erosion updates after initialization, and $s_y=\operatorname{Skeletonize}(y)$ the binary reference skeleton generated by the data loader using scikit-image. All operations for this term are restricted to the valid rectangular image domain. With $\epsilon=10^{-6}$, centreline precision and recall are
\begin{align}
P_s &= \frac{\sum_{u\in\Omega}s_{p,u}y_u+\epsilon}
{\sum_{u\in\Omega}s_{p,u}+\epsilon}, \label{eq:skprecision}\\
R_s &= \frac{\sum_{u\in\Omega}s_{y,u}p_u+\epsilon}
{\sum_{u\in\Omega}s_{y,u}+\epsilon}, \label{eq:skrecall}\\
\CL(p,y;s_y) &= 1-\frac{2P_sR_s+\epsilon}{P_s+R_s+\epsilon}. \label{eq:cl}
\end{align}
$P_s$ penalizes predicted centreline responses outside the reference mask, whereas $R_s$ rewards coverage of the annotated centreline. Their harmonic combination encourages continuity without guaranteeing that the final thresholded mask is topologically connected. The total supervised objective is
\begin{equation}
\mathcal L_{\mathrm{seg}}(p,y;s_y)=\BCE(p,y)+\Dice(p,y)+\lambda_{\mathrm{cl}}\CL(p,y;s_y),\quad \lambda_{\mathrm{cl}}=0.1.
\label{eq:seg}
\end{equation}
The valid-region mask excludes padded pixels from BCE and Dice, and skeleton morphology is evaluated after cropping to the valid rectangle. The public implementation \cite{repo} does not support partially annotated or nonrectangular valid regions for this term.
\subsection{Ensemble-aware refinement}
The refined member is trained not only to segment cracks independently but also to contribute to the deployed mixture. Let $p_s$ be the trainable member's probability map, and let $\hat p_i$ denote the cached prediction of frozen member $i$. Define the detached context $c$ and the mixture $q$ as
\begin{align}
c &= \operatorname{stopgrad}\!\left(\sum_{i\ne s} w_i\hat p_i\right),
\qquad \sum_{i\ne s}w_i=0.86, \label{eq:context}\\
q &= \operatorname{clip}\!\left(c+w_s p_s,\epsilon,1-\epsilon\right),
\qquad w_s=0.14. \label{eq:mix}
\end{align}
The context is not normalized to one; its total weight is 0.86. The cached predictions undergo the same geometric transformations as the input and target. We supervise the mixture using the actual label, rather than using the ensemble prediction as a pseudo-label:
\begin{align}
\mathcal L_{\mathrm{mix}} &= \BCE(q,y)+\Dice(q,y), \label{eq:mixloss}\\
\mathcal L_{\mathrm{total}} &=\mathcal L_{\mathrm{seg}}(p_s,y;s_y)+\lambda_{\mathrm{mix}}\mathcal L_{\mathrm{mix}}, \quad \lambda_{\mathrm{mix}}=0.5. \label{eq:total}
\end{align}
\begin{figure}[h]\centering
\begin{tikzpicture}
\node[ref,text width=2.6cm] (s) at (0,1) {Trainable MiT\\$p_s$};
\node[box,text width=2.6cm] (c) at (0,-.6) {Six frozen members\\cached context $c$};
\node[conv,text width=2.6cm] (mix) at (4.1,0) {Fixed mixture\\$q=c+0.14p_s$};
\node[box,text width=2.9cm] (aux) at (8.2,0) {Mixture loss\\$0.5(\mathrm{BCE}+\mathrm{Dice})$};
\node[box,text width=2.9cm] (sup) at (8.2,1.7) {Individual loss\\$\mathcal L_{\mathrm{seg}}$};
\node[conv,text width=2cm] (y) at (11.6,.85) {True label\\$y$};
\draw[arr] (s.east)--++(.3,0)|-(mix.west);\draw[arr] (c.east)--++(.3,0)|-(mix.west);\draw[arr] (mix)--(aux);\draw[arr] (s.east)--++(.6,0)|-(sup.west);\draw[arr] (y.west)--++(-.3,0)|-(sup.east);\draw[arr] (y.west)--++(-.3,0)|-(aux.east);
\node[smalllabel,text=orange] at (4.1,-1.05) {Gradient flows only through $p_s$};
\end{tikzpicture}
\caption{Ensemble-aware learning during refinement. Both losses use ground truth; cached teacher context is detached. Equation~\eqref{eq:mix} is clipped for numerical stability. The auxiliary loss is removed in the final supervised refit.}\label{fig:training}
\end{figure}
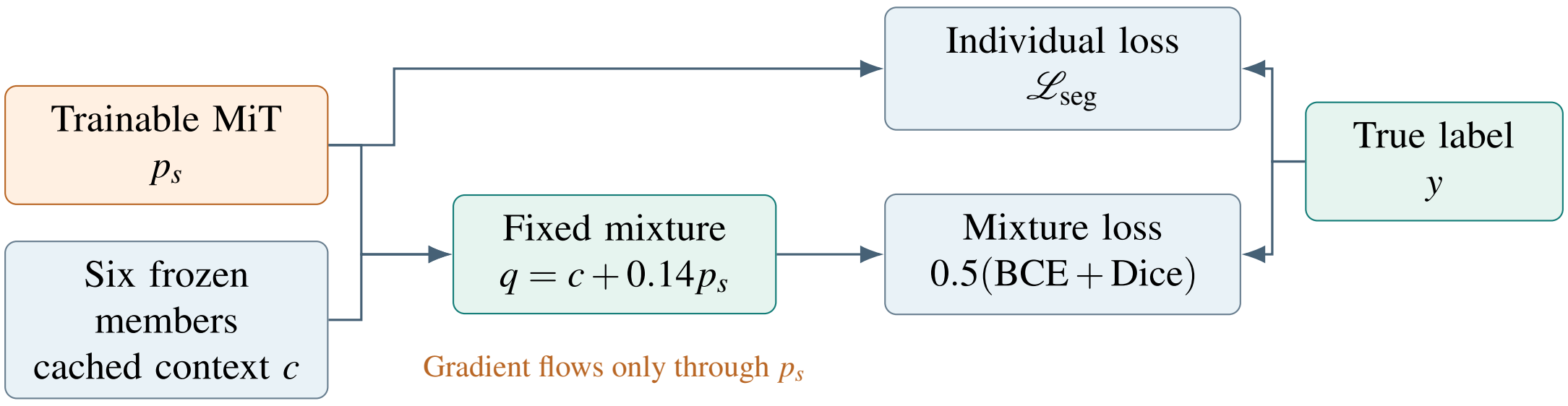
The fixed mixture matches the inference weights, although the training loss is not identical to the thresholded, flip-averaged benchmark metric. The auxiliary term can be evaluated without repeated teacher forward passes when the context is cached. The public repository provides this objective in \texttt{losses.py} and supports cached context through the manifest. The released \texttt{refined.json} sets the auxiliary weight to zero by default: it is a supervised reference recipe, not the exact historical refinement run. Reproducing the historical mixture training additionally requires its co-trained initialization, the original split and the six teacher caches, which are not released.
\subsection{Training and inference}
The released data pipeline converts RGB values to $[0,1]$ and applies ImageNet channel normalization ($\mu=(0.485,0.456,0.406)$, $\sigma=(0.229,0.224,0.225)$). RGB is replication-padded at the bottom/right to multiples of 32; labels, skeletons and validity masks are zero-padded. A native $378\times672$ image therefore becomes $384\times672$. Each horizontal and vertical flip is sampled independently with probability 0.5; brightness and contrast jitter uses factors in $[0.8,1.2]$ with probability 0.8. Training uses AdamW \cite{adamw}, cosine learning-rate decay \cite{cosine}, mixed precision and EMA. Batch size is four with two-step accumulation. Table~\ref{tab:train} separates the historical refinement objective from the public supervised settings. The refined model inherits co-trained MiT weights; the standalone model is a separate release checkpoint, not its exact initialization.
\begin{table}[h]\centering\small\caption{Documented training settings for the MiT models. Baseline settings refer to the supervised recipe; historical checkpoint provenance is in Table~\ref{tab:data}.}\label{tab:train}
\begin{tabularx}{\linewidth}{@{}Xccc@{}}\toprule Setting & Baseline recipe & Refinement & Final refit \\ \midrule
Epoch budget & 120 & 20 & 2 \\
Early-stop patience / minimum & -- & 6 / 8 & -- \\
Selected epoch & 52 (historical) & 11 & 2 \\
Encoder learning rate & $6\times10^{-5}$ & $2\times10^{-6}$ & $6\times10^{-7}$ \\
Decoder learning rate & $3\times10^{-4}$ & $10^{-5}$ & $3\times10^{-6}$ \\
Residual-head learning rate & -- & $2\times10^{-4}$ & $3\times10^{-5}$ \\
Weight decay / EMA & 0.01 / 0.99 & 0.01 / 0.99 & 0.01 / 0.99 \\
Warm-up epochs / LR floor & 3 / 0.05 & 1 / 0.10 & 1 / 0.10 \\
BN refresh batches & 120 & 84 & 84 \\
Centreline weight & 0.1 & 0.1 & 0.1 \\
Historical auxiliary weight & -- & 0.5 & -- \\
Released config auxiliary weight & 0 & 0 & 0 \\
\bottomrule\end{tabularx}\end{table}
For inference, define $\mathcal T=\{I,H,V,HV\}$ as identity, horizontal, vertical and combined flips. Let $p_i(t(x))$ denote a member prediction cropped back to the transformed native image. The final probability and binary mask are
\begin{equation}\bar p(x)=\frac{1}{4}\sum_{t\in\mathcal T} t^{-1}\!\left(\sum_{i=1}^{7}w_i p_i(t(x))\right),\qquad \hat y=\mathbf{1}[\bar p(x)\geq0.44].\end{equation}
The ensemble threshold was selected on the 200-image development set; it is not a validated optimum for either single checkpoint. The final system requires 28 member-view forward passes per image. The standalone release uses its historical padded-image flip geometry, inference batch size 1 and threshold 0.51; the refined checkpoint uses native-before-padding flips, inference batch size 4 and threshold 0.50. Neither individual checkpoint is claimed to achieve the ensemble score.
\section{Results and discussion}
\subsection{Benchmark performance}
The online platform pools pixel confusion counts across the hidden split. Crack IoU is $TP/(TP+FP+FN)$ and background IoU is $TN/(TN+FP+FN)$. mIoU is their average, while crack F1 is $2TP/(2TP+FP+FN)$. Precision, recall and overall accuracy use their standard binary definitions.
\begin{table}[h]\centering\small\caption{Reported official results on the same 300-image test split. All metrics are percentages. Differences are percentage points, not controlled component effects.}\label{tab:main}
\begin{tabularx}{\linewidth}{@{}Xrrrrrr@{}}\toprule System & mIoU & F1 & IoU$_c$ & Prec. & Rec. & Acc. \\ \midrule
Released MiT-B0 &81.73&79.48&65.95&80.50&78.49&97.62\\
\textbf{Full ensemble}&\textbf{82.83}&\textbf{80.96}&\textbf{68.00}&\textbf{80.85}&\textbf{81.06}&\textbf{97.76}\\
Difference &+1.10&+1.48&+2.05&+0.35&+2.57&+0.14\\ \bottomrule\end{tabularx}\end{table}
Table~\ref{tab:main} shows the measured difference between the standalone and full submission. The ensemble has higher crack recall and IoU, with a balanced precision--recall profile. Because the training histories and inference settings differ, the 1.10-point gain cannot be assigned exclusively to ensembling.
\begin{table}[h]\centering\small\caption{Leaderboard snapshot reported on 11 November 2026. Selected reference methods are listed separately. All values are percentages; rank does not imply statistical superiority.}\label{tab:leader}
\begin{tabularx}{\linewidth}{@{}rXrrrrrr@{}}\toprule Rank & Entry & mIoU & F1 & IoU$_c$ & Prec. & Rec. & Acc. \\ \midrule
1 &\textbf{djene-XDU (ours)} &\textbf{82.83}&80.96&68.00&80.85&81.06&97.76\\
2 & T &82.82&80.94&67.99&80.87&81.02&97.76\\
3 & 123xjl-CrackMix &82.62&80.69&67.64&80.36&81.03&97.72\\
4 & CHD-UNetR34 &82.58&80.65&67.58&79.63&81.70&97.70\\
5 & Astra &82.53&80.57&67.46&80.28&80.86&97.71\\
6 & UAVCrack-R10 &82.50&80.53&67.40&80.41&80.65&97.71\\
7 & UAV-fyk v4 &82.33&80.30&67.08&80.54&80.06&97.69\\
8 & UAV-fykv3 t47 &82.25&80.21&66.96&79.55&80.88&97.65\\
9 & UAV-fyk v3 &82.24&80.18&66.91&80.62&79.74&97.68\\
10 & UAVCrack-R4 &82.10&80.00&66.66&80.01&79.99&97.65\\
\bottomrule
\end{tabularx}\end{table}
The recorded first-place entry is 0.01 mIoU points ahead of the second entry, while the top ten span 0.73 points (82.83--82.10). The platform does not provide per-image scores or uncertainty intervals, and the difference at the top should not be interpreted as statistically meaningful. The date and rank are historical, not a claim about the current leaderboard.
\subsection{Submission history}
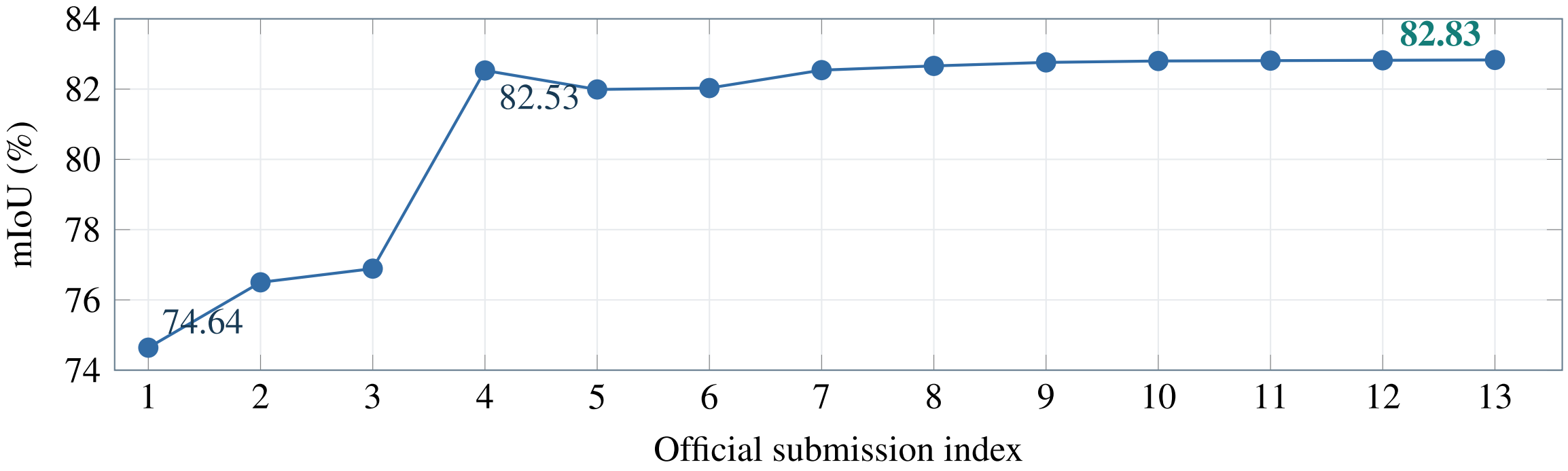
\begin{figure}[h]\centering
\begin{tikzpicture}\begin{axis}[width=.95\linewidth,height=5.0cm,xmin=.7,xmax=13.6,ymin=74,ymax=84,xtick={1,...,13},ytick={74,76,78,80,82,84},xlabel={Official submission index},ylabel={mIoU (\%)},grid=major,grid style={navy!10},axis line style={navy!65},tick label style={font=\small},label style={font=\small}]
\addplot[blue,thick,mark=*,mark size=2.4pt] coordinates {(1,74.64)(2,76.50)(3,76.89)(4,82.53)(5,81.99)(6,82.03)(7,82.54)(8,82.66)(9,82.76)(10,82.80)(11,82.81)(12,82.82)(13,82.83)};
\node[anchor=south west,font=\small,text=navy] at (axis cs:1,74.64){74.64};
\node[anchor=north west,font=\small,text=navy] at (axis cs:4,82.53){82.53};
\node[anchor=south east,font=\small\bfseries,text=teal] at (axis cs:13,82.83){82.83};
\end{axis}\end{tikzpicture}
\caption{Chronological platform scores from the thirteen recorded submissions. The line connects measurements for visualization; it is not a controlled learning curve or component ablation.}\label{fig:trajectory}
\end{figure}

Across thirteen submissions, mIoU increased from 74.64\% to 82.83\%. Figure~\ref{fig:trajectory} shows the observed sequence. Configuration records are incomplete, so these points are a development history, not an ablation study. In particular, the 5.64-point jump between submissions 3 and 4 cannot be assigned to an individual mechanism.
\subsection{Qualitative predictions}
\begin{figure}[h]\centering\includegraphics[width=.8\linewidth]{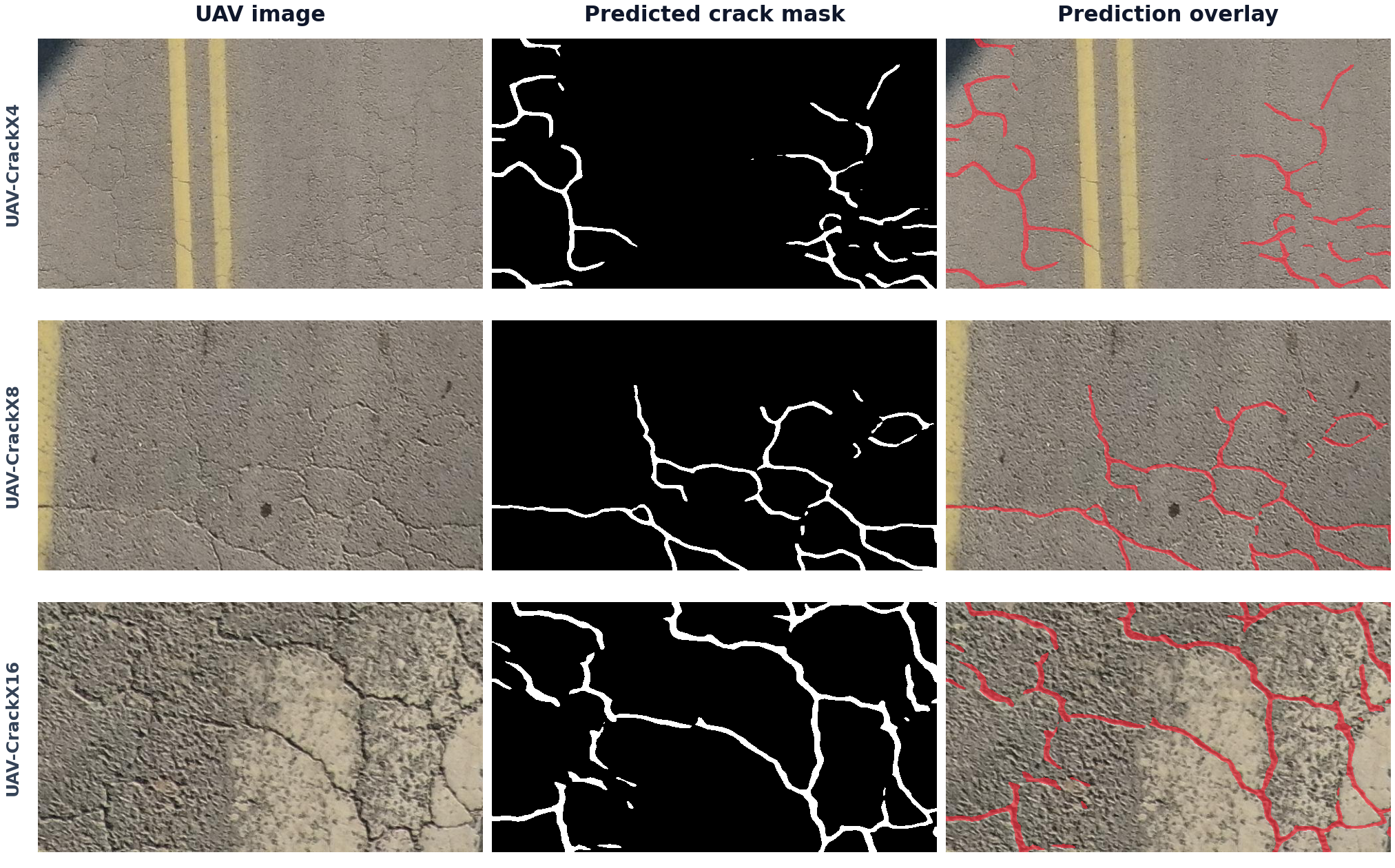}
\caption{Ensemble prediction examples on UAV-CrackX: input image, binary prediction and red overlay for the 4$\times$, 8$\times$ and 16$\times$ subsets. Hidden ground truth is unavailable.}\label{fig:qual}
\end{figure}

Figure~\ref{fig:qual} shows the reported ensemble prediction examples, covering three magnification subsets. The masks illustrate thin branches, junctions and dense crack patterns. Since hidden labels are not available, the examples demonstrate the appearance of the predictions rather than measured per-image accuracy. Shadows, blurred fine cracks and sealed joints remain possible failure cases.
\subsection{Limitations and reproducibility}

The reported comparison is transductive and is not directly equivalent to a strictly inductive supervised evaluation. The hidden test set was evaluated repeatedly during development and the same validation split was reused, so selection effects cannot be excluded. No controlled ablations isolate the native-resolution head, topology loss, mixture-aware loss, TTA or refit. In addition, no per-magnification statistics, independent multi-site evaluation or inference latency measurements are available. The seven-model ensemble is computationally more expensive than the released standalone model. Its outputs describe pixel-level cracks and do not establish structural safety.

The public repository \cite{repo} includes the model, data loading, losses, training and prediction modules, configuration examples, two checkpoints, and tests. It does not include all seven checkpoints, exact historical split lists or the full cross-supervision pipeline. The standalone checkpoint has an official score; the refined checkpoint has no independent hidden-set submission. Consequently, the release enables inference with the published MiT models and new supervised experiments, but not exact recreation of the complete 82.83\% submission.
\section{Conclusion}
This technical report documents \method, a UAV crack segmentation framework combining a heterogeneous ensemble, native-resolution residual refinement and topology-aware training. The full system achieved 82.83\% mIoU and 80.96\% crack F1 on the hidden UAV-CrackX test set, compared with 81.73\% mIoU for the released standalone model. The ground-truth-supervised mixture objective provides a practical approach to refining an ensemble member. Controlled ablations, independent inductive testing and connectivity-based evaluation are needed to establish the individual contributions and generalization of the framework.

\textbf{Code and data availability.} \url{https://github.com/djene-mengistu/UAV-Crack-Segmentation}.  
\textbf{Acknowledgements.} The author thanks the UAV-CrackX benchmark maintainers and the authors of the open-source models and losses used in this work.

\end{document}